\documentclass[10pt,twocolumn,letterpaper]{article}

\usepackage[pagenumbers]{cvpr} % arXiv version (clean layout + page numbers; shows real authors)

\usepackage{cuted}
\usepackage{afterpage} %< for strip environment

\usepackage{currfile} %< for \currfilebase macro

\usepackage{caption}
\usepackage{amsmath}
\usepackage{amssymb}
\usepackage{booktabs}
\usepackage{multirow}
\definecolor{cvprblue}{rgb}{0.21,0.49,0.74}
\iftoggle{cvprfinal}{%
  \usepackage[breaklinks,colorlinks,allcolors=cvprblue]{hyperref}%
}{%
  \usepackage[pagebackref,breaklinks,colorlinks,allcolors=cvprblue]{hyperref}%
}

\def\confName{CVPR}
\def\confYear{2027}

\newif\ifincludeappendix
\includeappendixtrue

\title{CurbDrive: Curbing Residual Perturbation via Late-Stage Bounded\\ Reliability Fusion for Safe End-to-End Driving}

\author{\normalsize
Linxuan Fang$^{1}$\quad Tengyuan Liu$^{1}$\quad Zhiqiang Yan$^{1}$\quad Changyin Sun$^{2}$\quad Yao Yu$^{1,3,\ast}$\\
{\footnotesize $^{1}$School of Artificial Intelligence, University of Science and Technology Beijing, Beijing, China}\\
{\footnotesize $^{2}$School of Artificial Intelligence, Anhui University, Hefei, China}\\
{\footnotesize $^{3}$Hebei Key Laboratory of Brain Computer Intelligence and Digital Therapy, University of Science and Technology Beijing, Beijing, China}\\
{\tt\scriptsize fanglinxuan2003@163.com, USTBlty@163.com, yzq6211@163.com, cysun@ahu.edu.cn, yuyao@ustb.edu.cn\hspace{2pt}{\scriptsize($^{\ast}$corr.\ author)}}
}

\begin{document}
\raggedbottom
\afterpage{\flushbottom}
\maketitle
% Figure 1 is inserted as a two-column float at the top of page 2, right after
% the first paragraph of the Introduction (see sec/1_intro.tex).  The old
% template teaser (fig/teaser.tex) is intentionally no longer input here.
\begin{abstract}
Even strong vision-only end-to-end driving planners, despite reliable routine cruising, remain vulnerable in short-horizon, safety-critical closed-loop interactions such as abrupt braking and tight-clearance maneuvers.
Full retraining or large-teacher distillation is costly and risks eroding native capabilities.
We present \textbf{CurbDrive}, a lightweight plug-in safety adaptation framework for frozen end-to-end planners without a separate external teacher during adaptation.
Through 11-variant closed-loop ablations and layer-wise diagnostics, we isolate two failure modes of naive agent-level fusion in multi-layer planning decoders: injecting agent-level cues into early-to-intermediate layers---even with gating and a 15\% cap---amplifies frozen-layer query drift and underperforms tail fusion in Driving Score (DS) on our 54-route ablation panel, whereas removing gating and capping at the tail layers triggers outlier residual spikes and closed-loop regression.
These diagnostics are consistent with early visual-attention perturbation leading to late braking, while ego-history inertia drives erroneous acceleration in sudden risk windows.
CurbDrive addresses both bottlenecks. \emph{Late-Stage Bounded Reliability Fusion} confines compact interaction and forecast readouts to the tail decoder layers under reliability gating, explicit zero-target fallback, and a stop-gradient 15\% relative norm cap; \emph{Risk-Window Asymmetric Safety Supervision} combines PID-aligned longitudinal braking, heading-corrected geometric clearance, anti-inertia history dropout, and clean-window speed preservation.
Instantiated on Orion-Lite with +0.995\% parameters and +2.32\% latency, CurbDrive raises Bench2Drive 220-route DS from 78.34 to 82.49 (+4.15), improves Strict Success Rate by +7.73 pp, cuts collisions by 22.1\%, and boosts emergency braking from 66.67\% to 78.33\%. Code will be made publicly available upon publication.
\end{abstract}
    
\section{Introduction}
\label{sec:intro}

End-to-end autonomous driving has achieved remarkable progress by unifying multi-view perception, motion forecasting, and trajectory planning within a single differentiable pipeline~\cite{stp3,transfuser,uniad,vad,sparsedrive}.
Modern query-based planners typically construct dense bird's-eye-view (BEV) or temporal multi-view visual tokens~\cite{bevformer,streampetr} and decode future ego trajectories via a multi-layer Transformer planning decoder~\cite{orion_lite}.
Despite strong open-loop imitation accuracy, visually pretrained planners still suffer from a pronounced open-loop-to-closed-loop gap~\cite{codevilla2019exploring,bevplanner}, exhibiting safety-critical failures---such as late braking, hesitant yielding, and cut-in collisions---on interactive benchmarks like Bench2Drive~\cite{bench2drive,carla}; open-loop ego-state metrics on nuScenes~\cite{nuscenes,admlp} remain imperfect proxies for such interactive safety.
A key limitation is that vision-only queries still lack explicit awareness of executed control feedback, ego-motion inertia, multi-agent interaction dynamics, and structured future motion cues of surrounding road users~\cite{gameformer,vadv2}.

\begin{figure*}[t]
  \centering
  \includegraphics[width=\linewidth]{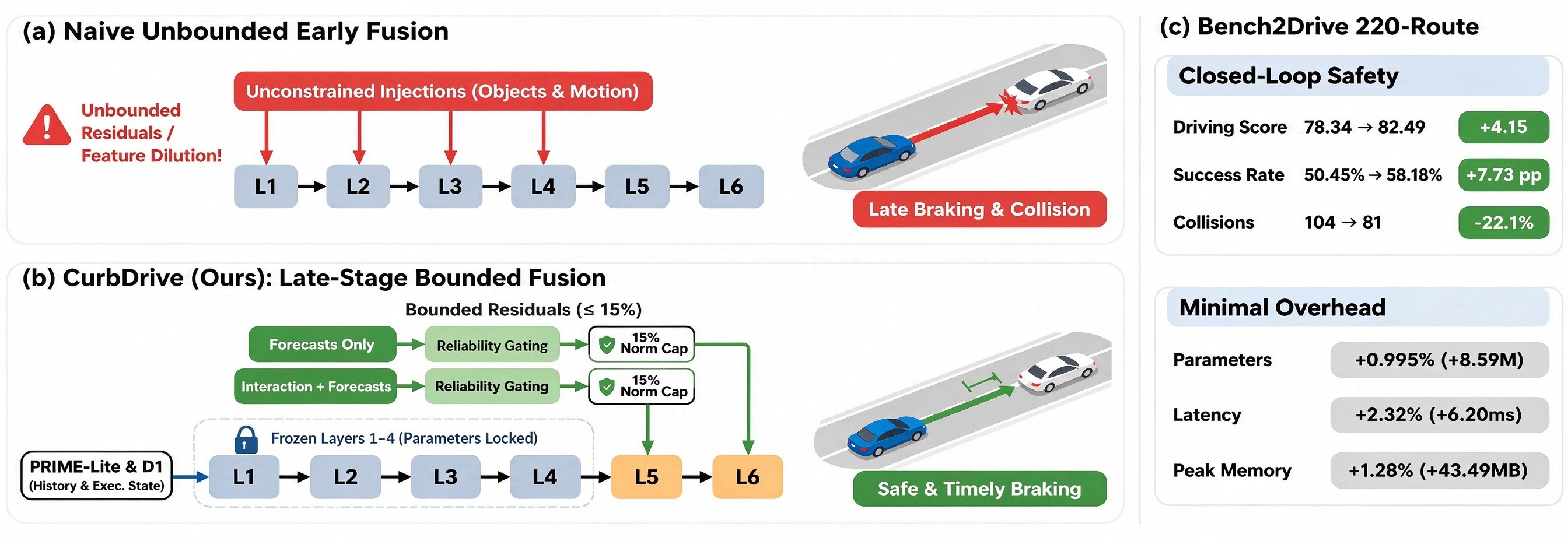}
  \vspace{-6pt}
  \caption{\textbf{Overview of CurbDrive.} (a) Schematic of naive unbounded early fusion, which injects unconstrained object and motion cues into Layers~1--4 of the 6-layer planning decoder, inducing outlier residuals, early visual representation perturbation, and late braking. (b) \textbf{CurbDrive (Ours)} freezes parameters of Layers~1--4 while injecting zero-initialized history and execution states (PRIME-Lite \& \textsc{D1}) at Layer~1, and confines agent-level readouts to Layers~5--6 (interaction + forecasts at Layer~5; forecasts only at Layer~6) under reliability gating and a $15\%$ relative norm cap ($\le 15\%$). (c) Closed-loop safety gains (Strict SR) and minimal computational overhead on the official Bench2Drive 220-route benchmark.}
  \label{fig:teaser}
  \vspace{-6pt}
\end{figure*}

Injecting sparse agent-level readouts into a pretrained planning decoder can help or hurt depending on fusion depth and residual magnitude (\cref{fig:teaser}a).
Injecting agent-level cues into early-to-intermediate layers---even with gating and a $15\%$ cap---amplifies frozen-layer query drift and underperforms tail fusion on our 54-route panel.
Removing gating and capping from the tail layers instead triggers outlier residual spikes and closed-loop regression, consistent with our early-perturbation diagnostics, while ego-history inertia drives erroneous acceleration in risk windows.

To resolve this tension, we present \textbf{CurbDrive}, a lightweight late-stage bounded fusion framework for multi-layer Transformer planning decoders.
Our key insight is to decouple \emph{smooth ego-state conditioning} from \emph{volatile agent-level interaction and forecast fusion} across both depth and residual magnitude.
Instantiated on the pretrained 6-layer planning decoder of Orion-Lite~\cite{orion_lite} (\cref{fig:teaser}b) and inspired by zero-initialized residual adaptation~\cite{controlnet,flamingo,rezero}, we freeze the visual backbone and lock Layers~1--4, injecting zero-initialized multi-source ego history (PRIME-Lite~\cite{prime}) and a 1-step execution-state adapter (\textsc{D1}) additively at Layer~1.
Agent-level readouts are confined to the tail Layers~5--6 (Layer~5: interaction + forecasts; Layer~6: forecasts only) and regulated by a query- and confidence-conditioned \emph{reliability gate} with explicit zero-target fallback and a stop-gradient hard \emph{15\% relative $L_2$-norm cap}; a two-stage schedule first aligns the adapters with all native weights frozen, then jointly adapts only Layers~5--6, yielding a bounded plug-in safety guardrail.

Evaluated on the official Bench2Drive 220-route benchmark~\cite{bench2drive}, CurbDrive strengthens Orion-Lite~\cite{orion_lite} (\cref{fig:teaser}c), raising Driving Score from $78.34$ to $82.49$ ($+4.15$), Strict Success Rate (Strict SR) from $50.45\%$ to $58.18\%$ ($+7.73$ pp), and reducing total collisions by $22.1\%$ ($104 \rightarrow 81$), at only $+0.995\%$ parameters, $+2.32\%$ latency, and $+1.28\%$ peak memory.

Our main contributions are summarized as follows:
\begin{itemize}
    \item \textbf{Diagnosis via two controlled comparisons.} Through controlled 54-route ablations and layer-wise diagnostics, we isolate two agent-level-fusion failure modes: early-to-intermediate injection amplifies frozen-layer query drift and underperforms tail-layer fusion; removing tail gating and capping yields outlier residual spikes and regression.
    \item \textbf{Late-stage bounded fusion (CurbDrive).} A lightweight plug-in architecture freezes early decoder layers, injects zero-initialized history and execution states at the decoder input, confines agent-level readouts to the tail layers, and bounds tail updates via reliability gating, explicit zero-target fallback, and a stop-gradient $15\%$ relative norm cap.
    \item \textbf{Strong closed-loop safety at negligible cost.} On Bench2Drive 220-route, CurbDrive delivers $+4.15$ Driving Score, $+7.73$\,pp Strict SR, and $-22.1\%$ collisions with $<\!1\%$ extra parameters, validated through ablations, diagnostics, and case studies.
\end{itemize}

\section{Related Work}
\label{sec:related}

\paragraph{End-to-End Autonomous Driving and Closed-Loop Planning.}
End-to-end driving systems map multi-view observations directly to planning trajectories~\cite{stp3,transfuser,uniad,vad,sparsedrive}.
Early fusion planners~\cite{transfuser,interfuser} aggregate camera/LiDAR features, whereas vision-centric architectures build dense BEV or temporal tokens~\cite{bevformer,streampetr}, decode perception, forecasting, and planning through unified Transformer queries~\cite{uniad,vad,sparsedrive,orion_lite}, and are further scaled by sparse unified Transformers~\cite{drivetransformer} and VLM-instructed planners~\cite{orion}.
Probabilistic action vocabularies and generative trajectory modeling~\cite{vadv2,genad,hydramdp} capture multi-modal behaviors; yet open-loop ego-state metrics on nuScenes~\cite{nuscenes,admlp} remain imperfect proxies, and models that excel in open-loop $L_2$ error frequently suffer compounding errors, late braking, and cut-in collisions under interactive simulation~\cite{codevilla2019exploring,bevplanner,carla,bench2drive}.
Rather than redesigning a heavy backbone, \textbf{CurbDrive} targets plug-in closed-loop safety atop a pretrained planning decoder~\cite{orion_lite} with under $1\%$ extra parameters.

\paragraph{History, Interaction, and Motion-Guided Planning.}
Reliable closed-loop planning requires ego-motion history, executed control feedback, and multi-agent future interactions beyond single-frame appearance.
Prior planning and motion-forecasting works incorporate structured agent-to-agent attention, game-theoretic interaction modeling, and multi-modal trajectory rollouts~\cite{qcnet,gameformer,plant}; in end-to-end driving, ego kinematic history or agent-level object/motion readouts are standard for temporal consistency~\cite{uniad,vad,sparsedrive}.
However, naive conditioning poses two hazards: ego-speed/history input can induce causal confusion and inertia in behavior cloning~\cite{codevilla2019exploring}, while our diagnostics show that unconstrained early-layer agent-level injection amplifies query drift and outlier residuals, plausibly perturbing dense visual representations.
\textbf{CurbDrive} resolves both by injecting smooth ego history (PRIME-Lite) and execution feedback (\textsc{D1}) at Layer~1 under zero initialization, while deferring volatile interaction and forecast readouts to Layers~5--6.

\paragraph{Frozen-Backbone Adaptation and Bounded Residual Fusion.}
Adapting pretrained models without degrading native representations has been studied via parameter-efficient fine-tuning and residual stabilization, including prompt tuning~\cite{jia2022vpt}, low-rank adaptation~\cite{lora}, zero-initialized branches~\cite{controlnet,rezero}, residual scaling~\cite{layerscale}, and zero-initialized tanh gating~\cite{flamingo}.
While zero initialization preserves identity and learnable gates suppress uninformative features on average, soft gating alone remains insufficient: noisy detections or abrupt cut-ins can still trigger outlier residuals that overwhelm the visual query norm.
MomADv2~\cite{momadv2} also applies a relative residual clip in query space (Eq.~14, bounded by $\rho\|Q\|_2$, with a valid-history indicator), while its Eq.~28 bounded sigmoid scaling belongs to a separate trajectory-refinement module; its focus is cross-intent historical planning-query refinement.
In contrast, \textbf{CurbDrive} targets early/tail-layer visual-manifold perturbation inside a frozen decoder, injects agent-level readouts at Layers~5--6, and uses a stop-gradient cap denominator plus an explicit fallback for zero valid detections.

\section{Methodology}
\label{sec:method}

\begin{figure*}[t]
  \centering
  \includegraphics[width=\linewidth]{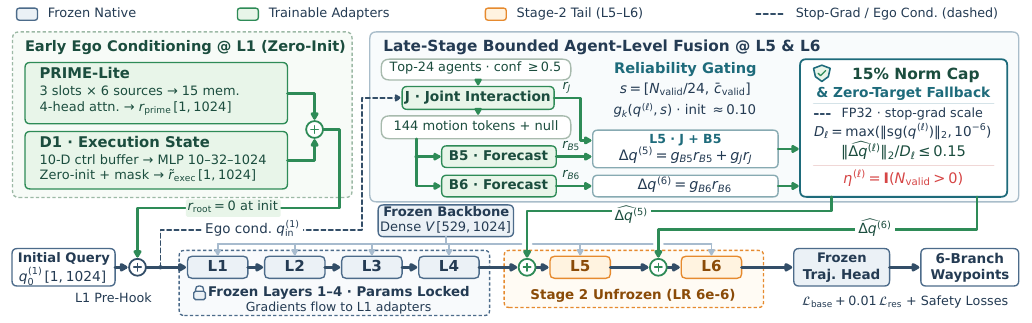}
  \vspace{-10pt}
  \caption{\textbf{Detailed architecture of CurbDrive.} Smooth ego-state residuals (PRIME-Lite and \textsc{D1}) enter additively at Layer~1 via a forward pre-hook while keeping Layers~1--4 frozen. Agent-level interaction (\textsc{J}) and motion-forecast (\textsc{B5}, \textsc{B6}) readouts are confined to Layers~5--6, where each tail update is regulated by confidence-aware reliability gating, an explicit zero-target fallback, and a stop-gradient $15\%$ relative $L_2$-norm cap.}
  \label{fig:arch}
  \vspace{-10pt}
\end{figure*}

\subsection{Problem Formulation and Overview}
\label{sec:method_overview}

We build \textbf{CurbDrive} atop a pretrained vision-centric end-to-end planner~\cite{orion_lite} whose planning head employs a 6-layer Transformer decoder (Layers~1--6) of hidden width $D{=}1024$.
At each frame, the decoder refines a single ego planning query $q^{(\ell)} \in \mathbb{R}^{1 \times D}$ ($\ell \in \{1,\dots,6\}$) by attending to dense cached visual tokens $V \in \mathbb{R}^{529 \times D}$ before decoding future waypoints through the native trajectory head.

Our central design principle is to \emph{decouple smooth ego-state conditioning from volatile agent-level scene reasoning} across both decoder depth and residual magnitude (\cref{fig:arch}).
Specifically, CurbDrive keeps the entire visual backbone, perception/motion heads, trajectory head, and decoder Layers~1--4 strictly frozen throughout training.
Smooth ego history (PRIME-Lite) and execution feedback (\textsc{D1}) are injected additively at Layer~1 with exact zero initialization, whereas sparse agent-level interaction (\textsc{J}) and forecast (\textsc{B}) readouts are deferred to Layers~5--6 under reliability gating and a hard $15\%$ relative norm cap.
Because every injection preserves the native query shape $\mathbb{R}^{1 \times D}$, CurbDrive attaches via lightweight forward pre-hooks without altering any native weight dimensions.

\subsection{Zero-Initialized Early Ego Conditioning}
\label{sec:method_l1}

To encode ego-motion dynamics and closed-loop control state without disturbing native visual cross-attention, two lightweight ego-state adapters inject into the Layer~1 query:

\paragraph{Multi-Source History (PRIME-Lite).}
PRIME-Lite aggregates $3$ temporal history slots over $6$ ego/scene sources (perception queries, motion tokens, GRU states, planning features, navigation/execution vectors, prior trajectories).
Sources are normalized, projected to $128$-D, pose-time encoded, and compressed into $15$ memory tokens by learned query pooling or FiLM modulation.
A 4-head cross-attention readout conditioned on the current ego-scene summary then summarizes these tokens and maps them back to $\mathbb{R}^{1 \times D}$ via a linear output projection, producing $r_{\text{prime}} \in \mathbb{R}^{1 \times D}$.

\paragraph{One-Step Execution-State Adapter (\textsc{D1}).}
\textsc{D1} encodes a $10$-D execution state from the latest control buffer (speeds, speed differences, yaw rate, lateral acceleration, and steer/throttle/brake commands) through a compact MLP ($\text{Linear}_{10\to32} \to \text{GELU} \to \text{LN} \to \text{Linear}_{32\to1024}$).
An execution validity mask yields $\tilde{r}_{\text{exec}} \in \mathbb{R}^{1 \times D}$, zeroed whenever execution feedback is unavailable.
Full per-source dimensions and the exact $10$-D feature specification are provided in Appendix~A.

\paragraph{Identity-Preserving L1 Injection.}
The two residuals are summed into a unified ego conditioning residual $r_{\text{root}} = r_{\text{prime}} + \tilde{r}_{\text{exec}}$ and added element-wise to the Layer~1 planning query via a forward pre-hook:
\begin{equation}
  q^{(1)}_{\text{in}} = q^{(1)}_0 + r_{\text{root}}, \qquad r_{\text{root}} = r_{\text{prime}} + \tilde{r}_{\text{exec}} \in \mathbb{R}^{1 \times D}.
  \label{eq:l1_inject}
\end{equation}
Both final linear projections of PRIME-Lite and \textsc{D1} are initialized with zero weights and zero biases, guaranteeing $r_{\text{root}} \equiv \mathbf{0}$ at initialization so training starts from exact identity with the pretrained base.
Gradients flow through frozen Layers~1--4 into both adapters, aligning their projections to the native query manifold; the conditioned ego representation $q^{(1)}_0 + r_{\text{root}}$ also feeds the downstream \textsc{J} module, keeping ego kinematics consistent across early and late fusion.

\subsection{Late-Stage Bounded Agent-Level Fusion}
\label{sec:method_tail}

Unlike smooth ego states, agent-level cues spike during cut-ins or noisy detections; CurbDrive therefore restricts these readouts to Layers~5--6, after Layers~1--4 extract undisturbed dense visual context.

\paragraph{Asymmetric Tail Readouts (\textsc{J} and \textsc{B}).}
From the top-$24$ candidate agents, we retain valid targets whose maximum class confidence is at least $0.5$ ($\ge0.5$).
A joint ego-agent interaction module (\textsc{J}) models ego-agent reasoning, producing an ego interaction residual $r_J \in \mathbb{R}^{1 \times D}$ and refined agent features for the forecast branch.
Two independent tail motion-forecast readout branches (\textsc{B5} and \textsc{B6}) then read $144$ ($24\times 6$) motion tokens (plus a learnable null token) to produce layer-specific forecast residuals $r_{B_5}, r_{B_6} \in \mathbb{R}^{1 \times D}$.
These readouts are assigned asymmetrically: Layer~5 fuses interaction and forecasts (\textsc{J}+\textsc{B5}), whereas Layer~6 refines with forecasts alone (\textsc{B6}, still observing \textsc{J}-updated motion tokens).

\paragraph{Confidence-Aware Reliability Gating.}
To weight each agent-level branch according to both planning context and detection quality, we compute a $2$-D scene reliability descriptor $\mathbf{s} = [N_{\text{valid}}/24,\; \bar{c}_{\text{valid}}] \in \mathbb{R}^2$, where $N_{\text{valid}}$ and $\bar{c}_{\text{valid}}$ denote the count and mean confidence of valid targets.
Each tail branch $k \in \{B_5, B_6, J\}$ employs an independent scalar gate $g_k(q, \mathbf{s}) \in (0, 1)$, computed through an identically structured per-branch hidden projection $h_k(q)$:
\begin{equation}
  h_k(q) = \operatorname{GELU}\!\big(\operatorname{Linear}_{1024 \to 32}(\operatorname{LN}(q))\big), \label{eq:gate_h}
\end{equation}
\begin{equation}
  g_k(q, \mathbf{s}) = \sigma\!\Big(\operatorname{Linear}_{34 \to 1}\big[\,h_k(q) \,\Vert\, \mathbf{s}\big]\Big), \label{eq:gate}
\end{equation}
where $\Vert$ denotes concatenation along the feature dimension.
Each gate's output layer is initialized with zero weights and bias $-2.2$ ($g_k \approx 0.10$), yielding conservative initial agent-level influence.
The gated pre-cap updates at Layers~5 and~6 are:
\begin{equation}
  \Delta q^{(5)} = g_{B_5}(q^{(5)}, \mathbf{s})\, r_{B_5} + g_J(q^{(5)}, \mathbf{s})\, r_J, \label{eq:tail_sum}
\end{equation}
\begin{equation}
  \Delta q^{(6)} = g_{B_6}(q^{(6)}, \mathbf{s})\, r_{B_6}.
\end{equation}

\paragraph{Stop-Gradient $15\%$ Norm Cap and Zero-Target Fallback.}
As our diagnostics in \cref{sec:exp} show, soft gating alone cannot prevent occasional outlier spikes exceeding $100\%$ of the query norm in safety-critical encounters.
We therefore enforce a hard relative $L_2$-norm cap $\rho{=}0.15$ on the \emph{combined} residual of each tail layer, computed in FP32 against a stop-gradient query norm:
\begin{equation}
  \gamma\big(\Delta q^{(\ell)}, q^{(\ell)}\big) =
    \frac{\|\Delta q^{(\ell)}\|_2}{\max\!\big(\|\operatorname{sg}(q^{(\ell)})\|_2,\; \epsilon\big)}, \label{eq:ratio}
\end{equation}
\begin{equation}
  \widehat{\Delta q}^{(\ell)} = \eta^{(\ell)}\,\Delta q^{(\ell)}\, \min\!\Big(1,\; \frac{\rho}{\max(\gamma,\; \epsilon)}\Big), \label{eq:cap}
\end{equation}
where $\operatorname{sg}(\cdot)$ denotes stop-gradient (\texttt{detach}), $\eta^{(\ell)} = \mathbb{I}(N_{\text{valid}} > 0)$ is the validity indicator, $\epsilon{=}10^{-6}$, and $\ell \in \{5, 6\}$.
The final tail input is $q^{(\ell)}_{\text{in}} = q^{(\ell)} + \widehat{\Delta q}^{(\ell)}$.
Three details matter: (i)~capping the \emph{summed} residual $\Delta q^{(5)}$ bounds total Layer-5 perturbation by $15\%$; (ii)~the stop-gradient denominator prevents inflating $\|q^{(\ell)}\|_2$ to bypass the bound; (iii)~the indicator $\eta^{(\ell)}$ disables sparse tail injection while retaining L1 ego conditioning when available.

\subsection{Safety Objectives and Two-Stage Training}
\label{sec:method_train}

We optimize a base imitation-and-anchoring objective alongside four near-horizon ($t\in\{1,2\}$, i.e., $0.5\,\text{s}$ and $1.0\,\text{s}$) risk-window safety terms:
\begin{equation}
\mathcal{L} = \mathcal{L}_{\text{base}} + 0.01\,\mathcal{L}_{\text{res}} + \lambda_e \sum_{k \in \mathcal{K}} w_k \mathcal{L}_k,
\label{eq:loss_total}
\end{equation}
where $\mathcal{K}=\{\text{long},\text{geo},\text{hist},\text{pres}\}$.
Here, $\mathcal{L}_{\text{base}}$ combines step-displacement, endpoint, and speed imitation losses with feature and 6-branch output anchoring to the frozen base; $\mathcal{L}_{\text{res}}=\frac{1}{2}\sum_{\ell=5}^{6}\mathbb{E}[\operatorname{mean}_d(u_{\ell,d}^2)/\max(\operatorname{mean}_d(\operatorname{sg}(q^{(\ell)}_d)^2),10^{-8})]$ regularizes the injected tail updates $u_\ell \equiv \widehat{\Delta q}^{(\ell)}$ ($\ell\in\{5,6\}$); and $(w_{\text{long}},w_{\text{geo}},w_{\text{hist}},w_{\text{pres}})=(0.30,0.25,0.02,0.03)$ are active from Epoch~1 under a two-epoch half-weight warm-up ($\lambda_e{=}0.5$ for Epochs~1--2; $\lambda_e{=}1.0$ for Epochs~3--10).
Each safety term applies masked one-sided Smooth-$L_1$ penalties over targeted anchors:
\begin{itemize}[leftmargin=*, itemsep=1pt, topsep=2pt]
  \item \textbf{Longitudinal Braking ($\mathcal{L}_{\text{long}}$):} Penalizes positive PID-aligned speed excess and forward overshoot along the expert heading on risk-braking frames.
  \item \textbf{Geometric Clearance ($\mathcal{L}_{\text{geo}}$):} Enforces 2D separating-axis (SAT) signed clearance (stop-grad yaw, differentiable centers) against class-capped expert margins ($0.25\,\text{m}$ vehicles, $0.40\,\text{m}$ pedestrians) on collision-free risk frames.
  \item \textbf{Anti-Inertia ($\mathcal{L}_{\text{hist}}$):} Independently zeroes \textsc{D1} and PRIME-Lite outputs with $p_{\text{drop}}{=}0.22$ on braking anchors and penalizes overspeed on dropped samples to prevent history-driven inertia.
  \item \textbf{Speed Preservation ($\mathcal{L}_{\text{pres}}$):} Penalizes unwarranted slowdown on verified hazard-free cruise and turn windows.
\end{itemize}

\noindent\textbf{Two-Stage Schedule.} We train for 10 epochs with per-stage AdamW while permanently freezing Layers~1--4, the visual backbone, perception/motion heads, and the trajectory head: Stage~1 (Epochs~1--4) trains only the adapters (PRIME-Lite, \textsc{D1}, \textsc{J}, \textsc{B5/B6}, and three gates) at \mbox{$6\times 10^{-5}$}; Stage~2 (Epochs~5--10) unfreezes only Layers~5--6 at \mbox{$6\times 10^{-6}$} with adapters at $4\times 10^{-5}$. Exact loss formulations, risk-window trigger thresholds, and base-loss coefficients are detailed in Appendix~A.

\section{Experiments}
\label{sec:exp}

\subsection{Experimental Setup}
\label{sec:exp_setup}

\begin{table}[t]
  \centering
  \footnotesize
  \renewcommand{\arraystretch}{0.84}
  \setlength{\tabcolsep}{2pt}
  \vspace{-2pt}
  \begin{tabular}{@{}l c c c@{}}
    \toprule
    Method & Venue & DS $\uparrow$ & SR (\%) $\uparrow$ \\
    \midrule
    \multicolumn{4}{@{}l}{\textit{Published camera-based reference results (reported SR)}} \\
    UniAD-Tiny~\cite{uniad} & CVPR'23 & 40.73 & 13.18 \\
    VAD~\cite{vad} & ICCV'23 & 42.35 & 15.00 \\
    SparseDrive~\cite{sparsedrive} & ICRA'25 & 44.54 & 16.71 \\
    UniAD-Base~\cite{uniad} & CVPR'23 & 45.81 & 16.36 \\
    MomADv2 (w/o feat. dist.)~\cite{momadv2} & arXiv'26 & 52.32 & 24.24 \\
    DriveTransformer-L~\cite{drivetransformer} & ICLR'25 & 63.46 & 35.01 \\
    ORION (7B VLM)~\cite{orion} & ICCV'25 & 77.74 & 54.62 \\
    Orion-Lite (reported)~\cite{orion_lite} & CVPRW'26 & 80.6 & 55.5 \\
    \midrule
    \multicolumn{4}{@{}l}{\textit{Paired local evaluation on official checkpoint (Strict SR)}} \\
    Orion-Lite Release$^*$~\cite{orion_lite} & Paired eval & 78.34 & 50.45 \\
    \textbf{CurbDrive$^*$ (Ours)} & Plug-in & \textbf{82.49} & \textbf{58.18} \\
    \bottomrule
  \end{tabular}
  \vspace{-2pt}
  \caption{\textbf{Bench2Drive 220-route comparison.} Upper block: published camera-based results (UniAD/VAD via Bench2DriveZoo; SparseDrive via its Bench2Drive evaluation; ORION runs a 7B VLM at inference; Orion-Lite distills from ORION) with originally reported SR. Lower block ($^*$): paired local evaluation on the official Orion-Lite checkpoint under fixed seeds (traffic~0, eval~90017) and Strict SR. CurbDrive surpasses both the paired base and 7B ORION at $+0.995\%$ parameters and $+2.32\%$ latency over Release.}
\label{tab:sota}
\end{table}

\begin{table*}[t]
  \centering
  \footnotesize
  \renewcommand{\arraystretch}{0.90}
  \setlength{\tabcolsep}{2pt}
  \begin{minipage}[t]{0.60\linewidth}
    \centering
    \vspace{0pt}
    \begin{tabular}{@{}lccr@{}}
      \toprule
      \textbf{(a) Official 220-Route Metrics \& Overhead} & \textbf{Release} & \textbf{CurbDrive} & \textbf{$\Delta$} \\
      \midrule
      Driving Score (DS) $\uparrow$ & 78.34 & \textbf{82.49} & \textbf{+4.15} \\
      Strict Success Rate (SR) $\uparrow$ & 50.45\% & \textbf{58.18\%} & \textbf{+7.73 pp} \\
      Route Completion (RC) $\uparrow$ & 94.15\% & \textbf{96.40\%} & +2.25 pp \\
      Completed Routes (Comp.) $\uparrow$ & 85.00\% & \textbf{90.00\%} & \textbf{+5.00 pp} \\
      Infraction Score (IS) $\uparrow$ & 0.817 & \textbf{0.849} & +0.032 \\
      Total Collisions (Veh / Ped / Stat) $\downarrow$ & 104 (79/3/22) & \textbf{81} (67/1/13) & \textbf{-22.1\%} \\
      Tick-limit terminations / Blocked $\downarrow$ & 16 / 7 & \textbf{9 / 5} & -7 / -2 \\
      \midrule
      Total Parameters (M) & 862.91 & 871.50 & +8.59 (+0.995\%) \\
      Mean Latency (ms / frame) & 267.29 & 273.49 & +6.20 (+2.32\%) \\
      Peak Allocated Memory (MB) & 3398.17 & 3441.66 & +43.49 (+1.28\%) \\
      \bottomrule
    \end{tabular}
  \end{minipage}\hfill
  \begin{minipage}[t]{0.38\linewidth}
    \centering
    \vspace{0pt}
    \begin{tabular}{@{}lcc@{}}
      \toprule
      \textbf{(b) Bench2Drive Abilities} & \textbf{Release} & \textbf{CurbDrive} \\
      \midrule
      Merging (80) & 33.75\% & 33.75\% \\
      Overtaking (45) & 62.22\% & \textbf{71.11\%} \\
      Emergency Brake (60) & 66.67\% & \textbf{78.33\%} \\
      Give Way (10) & 40.00\% & \textbf{50.00\%} \\
      Traffic Sign (94/95)$^\dagger$ & 66.67\% & \textbf{74.07\%} \\
      \midrule
      \textbf{Mean Ability}$^\dagger$ & 53.86\% & \textbf{61.45\%} \\
      \bottomrule
    \end{tabular}
    \vspace{4pt}
    \par\footnotesize\raggedright
    $^\dagger$Route~27582 lacks sign geometry; full 95-route bounds are $[66.32\%, 66.84\%]$ vs.\ $[73.68\%, 74.21\%]$, yielding Mean Ability $[53.79\%, 53.90\%]$ vs.\ $[61.38\%, 61.48\%]$ ($+7.58$\,pp under full 95-route bounds).
  \end{minipage}
  \vspace{-10pt}
  \caption{\textbf{Official Bench2Drive 220-route closed-loop evaluation and deployment overhead.} CurbDrive delivers a $+4.15$ Driving Score gain (paired 95\% bootstrap CI $[+1.55, +6.89]$), $+7.73$\,pp Strict SR, $-22.1\%$ collisions, and $+7.59$\,pp Mean Ability over the frozen Orion-Lite Release base~\cite{orion_lite}, while adding $<\!1\%$ parameters and $+2.32\%$ latency. DS differences use paired per-route bootstrap resampling (20,000 replicates; seed~17; 2.5/97.5 percentiles).}
  \label{tab:main220}
  \vspace{-10pt}
\end{table*}

\paragraph{Benchmarks and Metrics.}
We evaluate closed-loop driving safety on the official \textbf{Bench2Drive 220-route} benchmark~\cite{bench2drive} under CARLA~\cite{carla}, using identical traffic seed ($0$) and evaluation seed ($90017$) across all runs.
We report Driving Score (\textbf{DS}), Strict Success Rate (\textbf{SR}, percentage of completed routes without benchmark-counted infractions (excluding min-speed records)), Route Completion (\textbf{RC}, official mean per-route progress), Completed Routes (\textbf{Comp.}, percentage of fully finished routes), mean Infraction Score (\textbf{IS}), collision counts (Vehicle / Pedestrian / Static), and the five Bench2Drive driving ability scores.
For controlled component and architecture ablations, we evaluate on a fixed \textbf{54-route} closed-loop panel covering diverse interactive scenarios.
Offline trajectory accuracy and mechanism diagnostics (layer-wise query $L_2$ drift, pre-/post-cap residual ratios, and scalar gate responses) are evaluated on two locked anchor panels: \textbf{DEV} ($1{,}413$ anchors, $1{,}408$ with valid targets) and safety-\textbf{CRITICAL} ($980$ anchors, all with valid targets).

\paragraph{Training Data and Implementation.}
From the official Bench2Drive training split, 798 route-disjoint clips (184,553 frames at 10\,Hz) yield anchors every 5 frames (0.5\,s) with $\ge$3 valid future points, totaling 37,498 anchors; DEV (27 routes, 1,413 anchors) and held-out CRITICAL (24 routes, 980 anchors) share no training routes. We use batch size 16, per-stage AdamW (weight decay 0.01), 5\% linear warmup with cosine decay, $L_2$ clipping at 1.0, and top-24 candidates; seed 17 (multi-seed 17/42/100). On one RTX PRO 6000 Blackwell, the 10-epoch (4+6) loop takes 67.4\,min ($\approx$1.12\,h; 27.9 + 39.5\,min).

\paragraph{Efficiency Protocol.}
Runtime overhead is measured on an NVIDIA RTX PRO 6000 Blackwell GPU by replaying Route~25358 with identical sensor packets over $100$ synchronized timed steps covering full \texttt{agent.run\_step} latency and peak allocated GPU memory.

\subsection{Main Closed-Loop Results and Efficiency}
\label{sec:exp_main}

In Tab.~\ref{tab:sota}, CurbDrive exceeds published 7B ORION in DS ($+4.75$; $58.18\%$ Strict SR vs.\ $54.62\%$ reported SR under different protocols).

\paragraph{Safety gains stem from cleaner conflict resolution, not conservative crawling.}
A common pitfall of safety fine-tuning is trading progress for overcautious braking; CurbDrive avoids it: its $+4.15$ DS gain (Tab.~\ref{tab:main220}a; 95\% CI $[+1.55, +6.89]$) comes with fewer collisions ($-22.1\%$) and higher clean completion ($+7.73$\,pp Strict SR, $+5.00$\,pp completed routes), while Tick-limit terminations and blocked episodes drop ($16 \to 9$, $7 \to 5$), indicating that bounded late fusion resolves hazards rather than stalling.

\paragraph{Ability improvements align with tail reasoning while exposing a clear visual ceiling.}
On the Bench2Drive ability breakdown (\cref{tab:main220}b), the $+7.59$\,pp Mean Ability gain concentrates in reactive maneuvers---Emergency Brake ($+11.67$\,pp), Give Way ($+10.00$\,pp), Overtaking ($+8.89$\,pp)---where execution state, interaction, and forecasts inform deceleration and clearance; Merging stays flat ($33.75\%$), since freezing the backbone and Layers~1--4 preserves grounding cheaply but leaves lateral gap perception bounded by upstream features.

\paragraph{Plug-in bounded adaptation is deployment-cheap.}
Unlike redesigning a heavier encoder, CurbDrive attains these gains as a plug-in adapter with $<\!1\%$ parameters and $+2.32\%$ latency ($+6.20$\,ms), a favorable safety-efficiency frontier.

\subsection{Controlled Ablations on the 54-Route Panel}
\label{sec:exp_ablation}

Using the controlled 54-route ablations in \cref{tab:ablation54} (all fine-tuned variants trained with the fixed default seed~17), we dissect \emph{where} agent-level fusion must enter, \emph{why} hard bounding matters beyond soft gating, and \emph{how} the safety objectives interact.

\begin{table*}[t]
  \centering
  \footnotesize
  \renewcommand{\arraystretch}{0.90}
  \setlength{\tabcolsep}{4pt}
  \begin{tabular}{@{}llcccccc@{}}
    \toprule
    \textbf{Group} & \textbf{Variant} & \textbf{DS} $\uparrow$ & \textbf{$\Delta$ DS} & \textbf{Strict SR} $\uparrow$ & \textbf{Comp.} $\uparrow$ & \textbf{IS} $\uparrow$ & \textbf{Coll. (V/P/S)} $\downarrow$ \\
    \midrule
    \multirow{2}{*}{Baselines} & Orion-Lite Release (frozen base) & 76.90 & -4.49 & 46.30\% (25) & 83.33\% & 0.808 & 28 (22/0/6) \\
    & Pre-Safety Baseline (w/o Safety) & 78.32 & -3.08 & 51.85\% (28) & 81.48\% & 0.826 & 25 (21/1/3) \\
    \midrule
    \multirow{4}{*}{Architecture} & w/o B+J (PRIME-Lite \& D1 only) & 78.63 & -2.77 & 51.85\% (28) & 85.19\% & 0.823 & 26 (22/1/3) \\
    & Early B+J (inject at L2/L3 w/ gate \& cap) & 78.62 & -2.78 & \textbf{55.56\%} (30) & 83.33\% & 0.829 & 26 (19/0/7) \\
    & w/o Gate \& Cap (unbounded L5/L6) & 77.48 & -3.91 & 50.00\% (27) & 83.33\% & 0.818 & 26 (20/0/6) \\
    & w/o Cap Only (gate active, no 15\% cap) & 79.48 & -1.92 & 50.00\% (27) & 87.04\% & 0.834 & \textbf{21} (18/1/2) \\
    \midrule
    \multirow{4}{*}{Safety Loss} & w/o Longitudinal Braking ($w_{\text{long}}{=}0$) & 78.68 & -2.71 & 50.00\% (27) & 83.33\% & 0.830 & 24 (17/0/7) \\
    & w/o Geometric Clearance ($w_{\text{geo}}{=}0$) & 77.37 & -4.03 & 50.00\% (27) & 83.33\% & 0.814 & 28 (20/0/8) \\
    & w/o Anti-Inertia ($w_{\text{hist}}{=}0$, history drop $0\%$) & 79.54 & -1.85 & 53.70\% (29) & 85.19\% & 0.838 & 23 (18/1/4) \\
    & w/o Speed Preservation ($w_{\text{pres}}{=}0$) & 79.04 & -2.35 & 51.85\% (28) & \textbf{88.89\%} & 0.821 & 25 (20/0/5) \\
    \midrule
    \textbf{Ours} & \textbf{CurbDrive (Full, seed 17)} & \textbf{81.39} & \textbf{0.00} & \textbf{55.56\%} (30) & \textbf{88.89\%} & \textbf{0.843} & 22 (18/0/4) \\
    \bottomrule
  \end{tabular}
  \vspace{-10pt}
  \caption{\textbf{Controlled ablations on the 54-route closed-loop panel} (all fine-tuned variants use the fixed default training seed~17). Moving agent-level B+J fusion to early layers (L2/L3) or removing the bounded residual constraints degrades DS by $1.92$--$3.91$ points, and removing each safety component lowers the DS point estimate on this panel. Comp.: percentage of fully completed routes. Pre-Safety Baseline uses the identical 4+6-epoch architecture trained with $\mathcal{L}_{\text{base}}$, residual regularization, and a generic overspeed term ($0.10$), without the four risk-window safety losses or 22\% history dropout.}
  \label{tab:ablation54}
  \vspace{-10pt}
\end{table*}

\begin{figure*}[t]
  \centering
  \includegraphics[width=\linewidth]{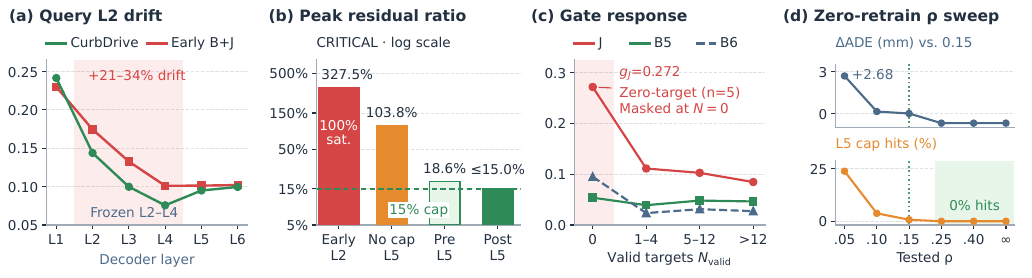}
  \vspace{-10pt}
  \caption{\textbf{Mechanism diagnostics on DEV and CRITICAL anchor panels.} (a) Early agent-level injection (\texttt{Early B+J}) elevates planning query $L_2$ drift across frozen Layers~2--4 ($+21\%$--$34\%$). (b) Cross-variant pre-cap peaks on CRITICAL: \texttt{w/o Cap Only} reaches $103.8\%$ versus CurbDrive's $18.6\%$ pre-cap, and the cap-trained model is clipped to $\le15.0\%$ post-cap. (c) Zero-target DEV anchors ($N_{\text{valid}}{=}0$, $n{=}5$; CRITICAL $n{=}0$) yield $g_J{=}0.272$, illustrating the utility of our explicit fallback $\eta^{(\ell)}{=}\mathbb{I}(N_{\text{valid}}>0)$. (d) Zero-retrain $\rho$ sweep with fixed trained weights shows $\rho{=}0.05$ over-clamps ($+2.68$\,mm ADE) while no clipping occurs for tested $\rho\ge 0.25$. Panels (a), (b), and (d) report CRITICAL; (c) merges DEV and CRITICAL.}
  \label{fig:mech}
  \vspace{-10pt}
\end{figure*}

\paragraph{Fusion depth matters as much as the agent-level features themselves.}
Removing agent-level interaction and forecasts (\texttt{w/o B+J}) verifies that smooth L1 ego conditioning alone cannot handle complex multi-agent hazards.
More strikingly, simply relocating B+J from Layers~5--6 to Layers~2--3 (\texttt{Early B+J})---even with gating and the $15\%$ cap intact---lowers 54-route DS to match \texttt{w/o B+J} ($78.62$ vs.\ $78.63$) while adding static collisions.
This aligns with our hypothesis: \emph{when} agent-level cues enter is decisive, since perturbing early visual decoding negates richer scene context.

\paragraph{Soft gating and hard capping address distinct failure regimes.}
Removing both bounding mechanisms at Layers~5--6 (\texttt{w/o Gate \& Cap}) collapses performance nearly back to the frozen base ($77.48$ vs.\ $76.90$), showing that unbounded tail fusion is still harmful.
Isolating the hard cap (\texttt{w/o Cap Only}) yields a subtler and more revealing contrast: total collision count stays comparable ($21$ vs.\ $22$), but one pedestrian collision emerges and Strict SR drops by $5.56$\,pp alongside a $-1.92$ DS drop; we therefore retain the cap.
Thus, soft gating suppresses routine noise on average, whereas the hard $15\%$ cap is consistent with mitigating rare high-severity failures when agent-level predictions spike.

\paragraph{Safety losses form a balanced equilibrium and generalize across seeds.}
Relative to the \texttt{Pre-Safety Baseline}, the four risk-window safety terms lift DS by $+3.08$ points, with geometric clearance and longitudinal braking providing the primary collision-avoidance signal.
Removing anti-inertia dropout or speed preservation still degrades IS and DS, showing that mitigating ego-history over-reliance and avoiding unnecessary slowdown both contribute to smoother closed-loop execution on this panel.
Finally, retraining CurbDrive across three random seeds ($17, 42, 100$) confirms that these gains are not an artifact of a single initialization: all three seeds consistently surpass the frozen base in DS ($79.77\pm1.43$ vs.\ $76.90$) and Strict SR ($54.32\%\pm1.07\%$ vs.\ $46.30\%$, low variance), with near-identical offline safety metrics including identical CRITICAL missed-braking counts (12/88; Appendix~B).

\subsection{Mechanism Diagnostics and Boundedness Analysis}
\label{sec:exp_mech}

\begin{figure*}[t]
  \centering
  \includegraphics[width=\linewidth]{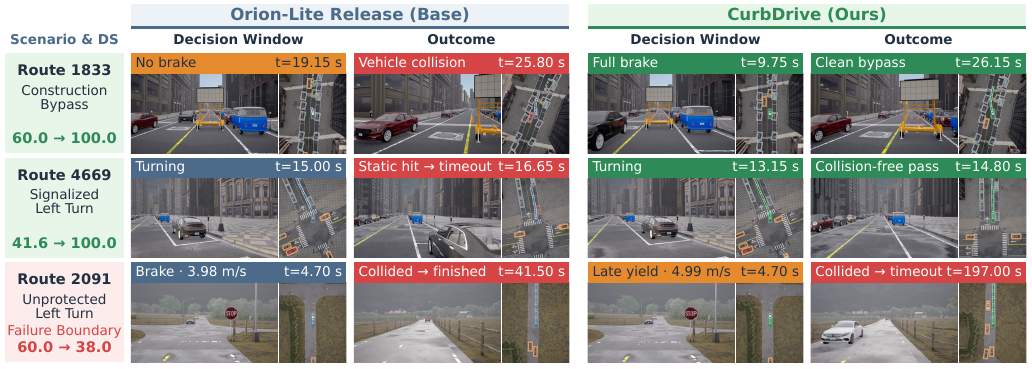}
  \vspace{-10pt}
  \caption{\textbf{Closed-loop qualitative comparisons on Bench2Drive.} Frames are spatially matched decision windows from independent runs, so the two vehicles in the construction-bypass case (Route~1833) appear at different simulation times. In Routes~1833 and 4669, CurbDrive executes timely braking and smooth collision-free traversal (DS~$100.0$), whereas Release collides or stalls; Route~2091 illustrates an honest failure boundary in an unprotected left turn where CurbDrive yields too late. All DS values shown in this figure are from qualitative replay runs. Additional qualitative sequences and demo videos will be released on the project page.}
  \label{fig:qual}
  \vspace{-10pt}
\end{figure*}

To examine the proposed mechanism, \cref{fig:mech} probes query drift, residuals, and gate behavior on DEV/CRITICAL (quantile tables in Appendix~C).

\paragraph{Early injection suffers from scale mismatch and permanent cap saturation.}
Relocating B+J to Layer~2 injects agent-level readouts into an early, cross-attention-coupled representation; \texttt{Early B+J} therefore generates extreme pre-cap residuals that saturate the $15\%$ norm cap on \textbf{100\% of valid anchors}, raising query $L_2$ drift across frozen Layers~2--4 by $21\%$--$34\%$. Deferring fusion to Layers~5--6 stabilizes visual context first, turning the cap from a saturated bottleneck into a rare emergency breaker ($<\!1\%$ of frames for the final seed 17; seed 42 reaches $1.43\%$ on CRITICAL).

\paragraph{The $15\%$ norm cap acts as a training-time regularizer, not merely a runtime clip.}
Comparing \texttt{w/o Cap Only} with cap-trained CurbDrive separates cross-variant pre-cap behavior from runtime clipping: without the cap, soft gating lets critical-scene L5 residuals reach \textbf{103.8\%} of the query norm, whereas cap training keeps \emph{pre-cap} L5 maxima at $16\%$--$24\%$ across three seeds and both DEV/CRITICAL panels (Seed~17: $18.6\%$--$19.3\%$), and the same model's runtime cap clips them to $\le15\%$ ($0$ violations). Zero-retrain $\rho$ sweeps with fixed trained weights show $\rho{=}0.05$ over-clamps corrections, whereas tested $\rho \ge 0.25$ never triggers because $\rho{=}0.15$ training already internalizes bounded dynamics.

\paragraph{Neural gates require explicit structural fallbacks at distribution boundaries.}
Overall, CurbDrive learns conservative gates ($g_{B_5}{=}0.046$, $g_{B_6}{=}0.029$, $g_J{=}0.100$), whereas on empty-scene DEV anchors ($N_{\text{valid}}{=}0$, $n{=}5$; none in CRITICAL) unmasked gates surge ($g_J{=}0.272$), illustrating the utility of the explicit $\mathbb{I}(N_{\text{valid}}{>}0)$ fallback in \cref{eq:cap} that disables sparse tail injection while retaining L1 ego conditioning when available.

\subsection{Qualitative Closed-Loop Analysis}
\label{sec:exp_qual}

\cref{fig:qual} contrasts two successes and one failure boundary:
\begin{itemize}
  \item \textbf{Proactive braking resolves interactive bottlenecks (Route~1833).} Approaching a two-way work-zone constriction, Release fails to brake at the matched frame and collides with oncoming traffic; CurbDrive brakes fully at the same point before a clean bypass, consistent with L1 execution awareness and bounded L5/L6 interaction contributing to timely yielding.
  \item \textbf{Geometric clearance prevents cascading stalls (Route~4669).} In a signalized left turn, a static collision makes Release stall until timeout, whereas CurbDrive exits smoothly ($20.2$\,s total route, DS $100.0$; clear pass at $t=14.80$\,s in Fig.~\ref{fig:qual}), consistent with small geometric gains mitigating deadlocks.
  \item \textbf{Failure boundary under frozen visual perception (Route~2091).} At an unsignalized junction with abrupt cross-traffic, CurbDrive yields too late relative to Release (target speed $4.99$ vs.\ $3.98$\,m/s at $4.70$\,s), causing collision and timeout; this points to a likely ceiling of frozen upstream perception, and is distinct from the separate flat Merging observation ($33.75\%$) in \cref{tab:main220}b.
\end{itemize}

\section{Limitations and Conclusion}
\label{sec:conclusion}

\paragraph{Limitations.}
First, freezing the visual backbone, perception/motion heads, and Layers~1--4 preserves native grounding at $<\!1\%$ overhead but leaves performance bounded by upstream perception, e.g., Route~2091's left-turn failure under abrupt cross-traffic.
Second, our diagnostics measure layer-wise query $L_2$ drift and residual ratios rather than visual-token attention entropy; inspecting attention maps is a worthwhile next step.
Third, although our risk-window losses use only standard training-set expert trajectories and boxes without an external teacher, their PID-aligned braking targets still reflect Bench2Drive/CARLA dynamics; validating transfer to other planners/benchmarks remains future work.
Finally, while our 220-route main gain ($+4.15$ DS) has a strictly positive 95\% bootstrap CI ($[+1.55, +6.89]$), smaller 54-route closed-loop panels exhibit high single-route variance under CARLA's multiplicative infraction penalties, underscoring the value of pairing closed-loop ablations with deterministic mechanism diagnostics.

\paragraph{Conclusion.}
We presented \textbf{CurbDrive}, a lightweight late-stage bounded fusion framework for strengthening pretrained end-to-end planners in closed-loop driving.
By decoupling smooth zero-initialized ego-state conditioning (PRIME-Lite and \textsc{D1}) at Layer~1 from volatile agent-level interaction and motion-forecast readouts restricted to Layers~5--6---regulated via confidence-aware reliability gating, an explicit zero-target fallback, and a stop-gradient $15\%$ relative norm cap---CurbDrive removes direct early-layer agent-level injection and curbs query drift and outlier residual spikes without disrupting native visual decoding.
On the official Bench2Drive 220-route benchmark, CurbDrive improves Driving Score by $+4.15$ ($78.34 \to 82.49$), Strict Success Rate by $+7.73$\,pp, and Mean Ability by $+7.59$\,pp while reducing collisions by $22.1\%$ at less than $1\%$ parameter and $2.32\%$ latency overhead.

\clearpage
{
    \small
    \bibliographystyle{ieeenat_fullname}
    \bibliography{main}

\begin{thebibliography}{31}
\providecommand{\natexlab}[1]{#1}
\providecommand{\url}[1]{\texttt{#1}}
\expandafter\ifx\csname urlstyle\endcsname\relax
  \providecommand{\doi}[1]{doi: #1}\else
  \providecommand{\doi}{doi: \begingroup \urlstyle{rm}\Url}\fi

\bibitem[Alayrac et~al.(2022)Alayrac, Donahue, Luc, Miech, Barr, Hasson, Lenc,
  Mensch, Millican, Reynolds, Ring, Rutherford, Cabi, Han, Gong, Samangooei,
  Monteiro, Menick, Borgeaud, Brock, Nematzadeh, Sharifzadeh, Bi{\'n}kowski,
  Barreira, Vinyals, Zisserman, and Simonyan]{flamingo}
Jean-Baptiste Alayrac, Jeff Donahue, Pauline Luc, Antoine Miech, Iain Barr,
  Yana Hasson, Karel Lenc, Arthur Mensch, Katherine Millican, Malcolm Reynolds,
  Roman Ring, Eliza Rutherford, Serkan Cabi, Tengda Han, Zhitao Gong, Sina
  Samangooei, Marianne Monteiro, Jacob~L Menick, Sebastian Borgeaud, Andy
  Brock, Aida Nematzadeh, Sahand Sharifzadeh, Miko{\l}aj Bi{\'n}kowski, Ricardo
  Barreira, Oriol Vinyals, Andrew Zisserman, and Kar{\'e}n Simonyan.
\newblock {Flamingo}: a visual language model for few-shot learning.
\newblock In \emph{Advances in Neural Information Processing Systems
  (NeurIPS)}, pages 23716--23736, 2022.

\bibitem[Bachlechner et~al.(2021)Bachlechner, Majumder, Mao, Cottrell, and
  McAuley]{rezero}
Thomas Bachlechner, Bodhisattwa~Prasad Majumder, Henry Mao, Gary Cottrell, and
  Julian McAuley.
\newblock {ReZero} is all you need: Fast convergence at large depth.
\newblock In \emph{Conference on Uncertainty in Artificial Intelligence (UAI)},
  pages 1352--1361. PMLR, 2021.

\bibitem[Caesar et~al.(2020)Caesar, Bankiti, Lang, Vora, Liong, Xu, Krishnan,
  Pan, Baldan, and Beijbom]{nuscenes}
Holger Caesar, Varun Bankiti, Alex~H. Lang, Sourabh Vora, Venice~Erin Liong,
  Qiang Xu, Anush Krishnan, Yu Pan, Giancarlo Baldan, and Oscar Beijbom.
\newblock {nuScenes}: A multimodal dataset for autonomous driving.
\newblock In \emph{Proceedings of the IEEE/CVF Conference on Computer Vision
  and Pattern Recognition (CVPR)}, pages 11618--11628, 2020.

\bibitem[Chitta et~al.(2023)Chitta, Prakash, Jaeger, Yu, Renz, and
  Geiger]{transfuser}
Kashyap Chitta, Aditya Prakash, Bernhard Jaeger, Zehao Yu, Katrin Renz, and
  Andreas Geiger.
\newblock {TransFuser}: Imitation with transformer-based sensor fusion for
  autonomous driving.
\newblock \emph{IEEE Transactions on Pattern Analysis and Machine
  Intelligence}, 45\penalty0 (11):\penalty0 12878--12895, 2023.

\bibitem[Codevilla et~al.(2019)Codevilla, Santana, Lopez, and
  Gaidon]{codevilla2019exploring}
Felipe Codevilla, Eder Santana, Antonio~M. Lopez, and Adrien Gaidon.
\newblock Exploring the limitations of behavior cloning for autonomous driving.
\newblock In \emph{Proceedings of the IEEE/CVF International Conference on
  Computer Vision (ICCV)}, pages 9328--9337, 2019.

\bibitem[Deinzer et~al.(2026)Deinzer, Baslan, Paparusso, Vaskevicius, Knott,
  and Palmieri]{prime}
Erik Deinzer, Naya Baslan, Luca Paparusso, Narunas Vaskevicius, Peter Knott,
  and Luigi Palmieri.
\newblock {PRIME}: Perception feedback with situational memory embeddings in
  {VLA} models, 2026.
\newblock arXiv preprint arXiv:2609.22040.

\bibitem[Dosovitskiy et~al.(2017)Dosovitskiy, Ros, Codevilla, Lopez, and
  Koltun]{carla}
Alexey Dosovitskiy, German Ros, Felipe Codevilla, Antonio Lopez, and Vladlen
  Koltun.
\newblock {CARLA}: An open urban driving simulator.
\newblock In \emph{Conference on Robot Learning (CoRL)}, pages 1--16. PMLR,
  2017.

\bibitem[Fu et~al.(2025)Fu, Zhang, Zhao, Cui, Liang, Zhang, Zhang, Xie, Wang,
  and Bai]{orion}
Haoyu Fu, Diankun Zhang, Zongchuang Zhao, Jianfeng Cui, Dingkang Liang, Chong
  Zhang, Dingyuan Zhang, Hongwei Xie, Bing Wang, and Xiang Bai.
\newblock {ORION}: A holistic end-to-end autonomous driving framework by
  vision-language instructed action generation.
\newblock In \emph{Proceedings of the IEEE/CVF International Conference on
  Computer Vision (ICCV)}, pages 24823--24834, 2025.

\bibitem[Gu et~al.(2026)Gu, Cavagnero, and Dubbelman]{orion_lite}
Jing Gu, Niccol\`o Cavagnero, and Gijs Dubbelman.
\newblock {Orion-Lite}: Distilling {LLM} reasoning into efficient vision-only
  driving models.
\newblock In \emph{Proceedings of the IEEE/CVF Conference on Computer Vision
  and Pattern Recognition (CVPR) Workshops}, pages 862--871, 2026.

\bibitem[Hu et~al.(2022{\natexlab{a}})Hu, Shen, Wallis, Allen-Zhu, Li, Wang,
  Wang, and Chen]{lora}
Edward~J. Hu, Yelong Shen, Phillip Wallis, Zeyuan Allen-Zhu, Yuanzhi Li, Shean
  Wang, Lu Wang, and Weizhu Chen.
\newblock {LoRA}: Low-rank adaptation of large language models.
\newblock In \emph{International Conference on Learning Representations
  (ICLR)}, 2022{\natexlab{a}}.

\bibitem[Hu et~al.(2022{\natexlab{b}})Hu, Chen, Wu, Li, Yan, and Tao]{stp3}
Shengchao Hu, Li Chen, Penghao Wu, Hongyang Li, Junchi Yan, and Dacheng Tao.
\newblock {ST-P3}: End-to-end vision-based autonomous driving via
  spatial-temporal feature learning.
\newblock In \emph{European Conference on Computer Vision (ECCV)}, pages
  533--549. Springer, 2022{\natexlab{b}}.

\bibitem[Hu et~al.(2023)Hu, Yang, Chen, Li, Sima, Zhu, Chai, Du, Lin, Wang, Lu,
  Jia, Liu, Dai, Qiao, and Li]{uniad}
Yihan Hu, Jiazhi Yang, Li Chen, Keyu Li, Chonghao Sima, Xizhou Zhu, Siqi Chai,
  Senyao Du, Tianwei Lin, Wenhai Wang, Lewei Lu, Xiaosong Jia, Qiang Liu,
  Jifeng Dai, Yu Qiao, and Hongyang Li.
\newblock Planning-oriented autonomous driving.
\newblock In \emph{Proceedings of the IEEE/CVF Conference on Computer Vision
  and Pattern Recognition (CVPR)}, pages 17853--17862, 2023.

\bibitem[Huang et~al.(2023)Huang, Liu, and Lv]{gameformer}
Zhiyu Huang, Haochen Liu, and Chen Lv.
\newblock {GameFormer}: Game-theoretic modeling and learning of
  transformer-based interactive prediction and planning for autonomous driving.
\newblock In \emph{Proceedings of the IEEE/CVF International Conference on
  Computer Vision (ICCV)}, pages 3880--3890, 2023.

\bibitem[Jia et~al.(2022)Jia, Tang, Chen, Cardie, Belongie, Hariharan, and
  Lim]{jia2022vpt}
Menglin Jia, Luming Tang, Bor-Chun Chen, Claire Cardie, Serge Belongie, Bharath
  Hariharan, and Ser-Nam Lim.
\newblock Visual prompt tuning.
\newblock In \emph{Proceedings of the European Conference on Computer Vision
  (ECCV)}, pages 709--727. Springer, 2022.

\bibitem[Jia et~al.(2024)Jia, Yang, Li, Zhang, and Yan]{bench2drive}
Xiaosong Jia, Zhenjie Yang, Qifeng Li, Zhiyuan Zhang, and Junchi Yan.
\newblock {Bench2Drive}: Towards multi-ability benchmarking of closed-loop
  end-to-end autonomous driving.
\newblock In \emph{Advances in Neural Information Processing Systems (NeurIPS),
  Datasets and Benchmarks Track}, pages 819--844, 2024.

\bibitem[Jia et~al.(2025)Jia, You, Zhang, and Yan]{drivetransformer}
Xiaosong Jia, Junqi You, Zhiyuan Zhang, and Junchi Yan.
\newblock {DriveTransformer}: Unified transformer for scalable end-to-end
  autonomous driving.
\newblock In \emph{International Conference on Learning Representations
  (ICLR)}, 2025.

\bibitem[Jiang et~al.(2023)Jiang, Chen, Xu, Liao, Chen, Zhou, Zhang, Liu,
  Huang, and Wang]{vad}
Bo Jiang, Shaoyu Chen, Qing Xu, Bencheng Liao, Jiajie Chen, Helong Zhou, Qian
  Zhang, Wenyu Liu, Chang Huang, and Xinggang Wang.
\newblock {VAD}: Vectorized scene representation for efficient autonomous
  driving.
\newblock In \emph{Proceedings of the IEEE/CVF International Conference on
  Computer Vision (ICCV)}, pages 8306--8316, 2023.

\bibitem[Jiang et~al.(2026)Jiang, Chen, Gao, Liao, Zhang, Liu, and Wang]{vadv2}
Bo Jiang, Shaoyu Chen, Hao Gao, Bencheng Liao, Qian Zhang, Wenyu Liu, and
  Xinggang Wang.
\newblock {VADv2}: End-to-end vectorized autonomous driving via probabilistic
  planning.
\newblock In \emph{International Conference on Learning Representations
  (ICLR)}, pages 68886--68900, 2026.

\bibitem[Li et~al.(2022)Li, Wang, Li, Xie, Sima, Lu, Qiao, and Dai]{bevformer}
Zhiqi Li, Wenhai Wang, Hongyang Li, Enze Xie, Chonghao Sima, Tong Lu, Yu Qiao,
  and Jifeng Dai.
\newblock {BEVFormer}: Learning bird's-eye-view representation from
  multi-camera images via spatiotemporal transformers.
\newblock In \emph{European Conference on Computer Vision (ECCV)}, pages 1--18.
  Springer, 2022.

\bibitem[Li et~al.(2024{\natexlab{a}})Li, Li, Wang, Lan, Yu, Ji, Li, Zhu,
  Kautz, Wu, Jiang, and Alvarez]{hydramdp}
Zhenxin Li, Kailin Li, Shihao Wang, Shiyi Lan, Zhiding Yu, Yishen Ji, Zhiqi Li,
  Ziyue Zhu, Jan Kautz, Zuxuan Wu, Yu-Gang Jiang, and Jose~M. Alvarez.
\newblock {Hydra-MDP}: End-to-end multimodal planning with multi-target
  hydra-distillation, 2024{\natexlab{a}}.
\newblock arXiv preprint arXiv:2406.06978.

\bibitem[Li et~al.(2024{\natexlab{b}})Li, Yu, Lan, Li, Kautz, Lu, and
  Alvarez]{bevplanner}
Zhiqi Li, Zhiding Yu, Shiyi Lan, Jiahan Li, Jan Kautz, Tong Lu, and Jose~M.
  Alvarez.
\newblock Is ego status all you need for open-loop end-to-end autonomous
  driving?
\newblock In \emph{Proceedings of the IEEE/CVF Conference on Computer Vision
  and Pattern Recognition (CVPR)}, pages 14864--14873, 2024{\natexlab{b}}.

\bibitem[Renz et~al.(2023)Renz, Chitta, Mercea, Koepke, Akata, and
  Geiger]{plant}
Katrin Renz, Kashyap Chitta, Otniel-Bogdan Mercea, A.~Sophia Koepke, Zeynep
  Akata, and Andreas Geiger.
\newblock {PlanT}: Explainable planning transformers via object-level
  representations.
\newblock In \emph{Conference on Robot Learning (CoRL)}, pages 459--470. PMLR,
  2023.

\bibitem[Shao et~al.(2023)Shao, Wang, Chen, Li, and Liu]{interfuser}
Hao Shao, Letian Wang, Ruobing Chen, Hongsheng Li, and Yu Liu.
\newblock Safety-enhanced autonomous driving using interpretable sensor fusion
  transformer.
\newblock In \emph{Conference on Robot Learning (CoRL)}, pages 726--737. PMLR,
  2023.

\bibitem[Song et~al.(2026)Song, Zhang, Liu, Wu, Yang, Xu, Sun, Wang, Xu, Jia,
  and Luo]{momadv2}
Ziying Song, Shengkai Zhang, Lin Liu, Peiliang Wu, Lei Yang, Dongyang Xu, Bin
  Sun, Li Wang, Shaoqing Xu, Caiyan Jia, and Yadan Luo.
\newblock {MomADv2}: Reliable temporal memory for end-to-end autonomous
  driving, 2026.
\newblock arXiv preprint arXiv:2608.23405.

\bibitem[Sun et~al.(2025)Sun, Lin, Shi, Zhang, Wu, and Zheng]{sparsedrive}
Wenchao Sun, Xuewu Lin, Yining Shi, Chuang Zhang, Haoran Wu, and Sifa Zheng.
\newblock {SparseDrive}: End-to-end autonomous driving via sparse scene
  representation.
\newblock In \emph{IEEE International Conference on Robotics and Automation
  (ICRA)}, pages 8795--8801, 2025.

\bibitem[Touvron et~al.(2021)Touvron, Cord, Sablayrolles, Synnaeve, and
  J{\'e}gou]{layerscale}
Hugo Touvron, Matthieu Cord, Alexandre Sablayrolles, Gabriel Synnaeve, and
  Herv{\'e} J{\'e}gou.
\newblock Going deeper with image transformers.
\newblock In \emph{Proceedings of the IEEE/CVF International Conference on
  Computer Vision (ICCV)}, pages 32--42, 2021.

\bibitem[Wang et~al.(2023)Wang, Liu, Wang, Li, and Zhang]{streampetr}
Shihao Wang, Yingfei Liu, Tiancai Wang, Ying Li, and Xiangyu Zhang.
\newblock Exploring object-centric temporal modeling for efficient multi-view
  {3D} object detection.
\newblock In \emph{Proceedings of the IEEE/CVF International Conference on
  Computer Vision (ICCV)}, pages 3598--3608, 2023.

\bibitem[Zhai et~al.(2023)Zhai, Feng, Du, Mao, Liu, Tan, Zhang, Ye, and
  Wang]{admlp}
Jiang-Tian Zhai, Ze Feng, Jinhao Du, Yongqiang Mao, Jiang-Jiang Liu, Zichang
  Tan, Yifu Zhang, Xiaoqing Ye, and Jingdong Wang.
\newblock Rethinking the open-loop evaluation of end-to-end autonomous driving
  in {nuScenes}, 2023.
\newblock arXiv preprint arXiv:2305.10430.

\bibitem[Zhang et~al.(2023)Zhang, Rao, and Agrawala]{controlnet}
Lvmin Zhang, Anyi Rao, and Maneesh Agrawala.
\newblock Adding conditional control to text-to-image diffusion models.
\newblock In \emph{Proceedings of the IEEE/CVF International Conference on
  Computer Vision (ICCV)}, pages 3813--3824, 2023.

\bibitem[Zheng et~al.(2024)Zheng, Song, Guo, Zhang, and Chen]{genad}
Wenzhao Zheng, Ruiqi Song, Xianda Guo, Chenming Zhang, and Long Chen.
\newblock {GenAD}: Generative end-to-end autonomous driving.
\newblock In \emph{European Conference on Computer Vision (ECCV)}, pages
  87--104. Springer, 2024.

\bibitem[Zhou et~al.(2023)Zhou, Wang, Li, and Huang]{qcnet}
Zikang Zhou, Jianping Wang, Yung-Hui Li, and Yu-Kai Huang.
\newblock Query-centric trajectory prediction.
\newblock In \emph{Proceedings of the IEEE/CVF Conference on Computer Vision
  and Pattern Recognition (CVPR)}, pages 17863--17873, 2023.

\end{thebibliography}
}

\ifincludeappendix
\clearpage
\appendix
% =====================================================================
%  Supplementary Material (Appendix A--C) for arXiv/preprint mode
%  Compiled only when \ifincludeappendix is true in main.tex.
% =====================================================================
\renewcommand{\thetable}{S\arabic{table}}
\setcounter{table}{0}
\renewcommand{\theequation}{S\arabic{equation}}
\setcounter{equation}{0}
\renewcommand{\theHequation}{supp.\arabic{equation}}
\renewcommand{\thefigure}{S\arabic{figure}}
\setcounter{figure}{0}

\onecolumn
\begin{center}
{\LARGE\bfseries Appendix}\\[3pt]
{\normalsize \emph{CurbDrive: Curbing Residual Perturbation via Late-Stage Bounded Reliability Fusion for Safe End-to-End Driving}}
\end{center}
\vspace{2pt}

\refstepcounter{section}
\section*{Appendix A: Architecture Details, Exact Safety Losses, and Implementation}
\label{app:a}

\subsection*{A.1. PRIME-Lite Multi-Source Memory}
PRIME-Lite consumes three temporal history slots. Each slot is layer-normalized and projected by a linear layer to a $128$-D embedding; the three slots are concatenated along the token dimension, and each source performs one readout that is compressed into a $15\times128$ memory bank with allocation $4+4+4+1+1+1$ for the six sources below. A 4-head cross-attention readout conditioned on the current ego-scene summary summarizes these $15$ tokens and projects them to a $1\times1024$ residual. The internal residual scale is initialized to $\sigma(-\ln 9)=0.1$, and the final linear projection is zero-initialized.

\begin{center}
  \footnotesize
  \renewcommand{\arraystretch}{0.92}
  \setlength{\tabcolsep}{3pt}
  \begin{tabular}{@{}l p{8.0cm} c c c@{}}
    \toprule
    Source & Content & Raw shape & Projected & Memory \\
    \midrule
    \textbf{Q} & Concatenated 24 detection + 24 map latents & $48\times256$ & $144\times128$ & $4\times128$ (pool) \\
    \textbf{M} & Frozen motion head latents (24 agents $\times$ 6 modes) & $144\times256$ & $432\times128$ & $4\times128$ (pool) \\
    \textbf{S} & Native GRU 6-step output states & $6\times1024$ & $18\times128$ & $4\times128$ (pool) \\
    \textbf{R} & Native student \texttt{ego\_feature} & $1\times4096$ & $3\times128$ & $1\times128$ (FiLM) \\
    \textbf{P} & 6-D nav command one-hot + 10-D D1 state & $1\times16$ & $3\times128$ & $1\times128$ (FiLM) \\
    \textbf{T} & 6 planning branches $\times$ 6-step cumulative 2D trajectories & $1\times72$ & $3\times128$ & $1\times128$ (FiLM) \\
    \bottomrule
  \end{tabular}
  \captionof{table}{\textbf{PRIME-Lite multi-source memory specification.} Each source is normalized and projected to $128$-D; the three history slots are concatenated along tokens, and the per-source readouts are pooled to $15\times128$ memory tokens ($4+4+4+1+1+1$).}
  \label{tab:s1}
\end{center}

\subsection*{A.2. D1 10-D Execution State Specification}
D1 reads slot 0 of the execution buffer, passes the state through an MLP ($10\!\to\!32\!\to\!\text{GELU}\!\to\!\text{LN}\!\to\!1024$, final layer zero-initialized), and multiplies the output by a validity mask. Valid execution requires three observations---current $t_i$, roughly $0.5$\,s earlier $t_j$, and roughly $1.0$\,s earlier $t_k$---to all be valid, with a matching tolerance of $0.051$\,s at a fixed $0.5$\,s spacing. The yaw rate is $\dot{\psi}=\operatorname{wrap}_{[-\pi,\pi)}(\psi_i-\psi_j)/0.5$. Control quantities use same-frame annotations offline and the previously issued command online.

\begin{center}
  \footnotesize
  \renewcommand{\arraystretch}{0.92}
  \setlength{\tabcolsep}{3pt}
  \begin{tabular}{@{}c l p{10.2cm}@{}}
    \toprule
    \# & Quantity & Definition and normalization \\
    \midrule
    1 & Ego speed & $v_i/15$ \\
    2 & 0.5\,s longitudinal acceleration & $(v_i-v_j)/(0.5\times5)$ \\
    3 & Yaw rate & $\dot{\psi}$ in rad/s (unscaled) \\
    4 & Lateral acceleration proxy & $v_i\dot{\psi}/3$ \\
    5 & Ego speed (duplicate channel) & $v_i/15$ \\
    6 & Zero-padded channel (constant 0) & $0$ \\
    7 & Executed steer & raw \\
    8 & Executed throttle & raw \\
    9 & Executed brake & raw \\
    10 & 1.0\,s longitudinal acceleration & $(v_i-v_k)/(1.0\times5)$ \\
    \bottomrule
  \end{tabular}
  \captionof{table}{\textbf{D1 ten-dimensional execution state.} The state is standardized and validity-masked; slots 5--6 are fixed duplicate/zero-padded channels retained for checkpoint interface compatibility, and slots 7--9 are raw control commands.}
  \label{tab:s2}
\end{center}

\subsection*{A.3. Exact Base and Safety Loss Formulations}
The base objective uses fixed coefficients and event-frame reweighting:
\begin{align}
\mathcal{L}_{\text{base}} ={}& L_{\text{step}} + 0.50\,L_{\text{end}} + 0.25\,L_{\text{vel}} \nonumber\\
& + 0.10\,L_{\text{feat}} + 0.08\,L_{\text{out}},
\end{align}
where event-frame valid steps are weighted by $2$, the remaining valid steps by $1$, and invalid steps by $0$; $L_{\text{step}}$ is a coordinate $L_1$ loss on the $0.5$\,s displacement increments $p_{it},y_{it}$; $L_{\text{end}}$ is a weighted RMS distance at the valid $3$\,s endpoint; $L_{\text{vel}}$ is the absolute difference of displacement norms divided by $0.5$\,s; $L_{\text{feat}}$ is an $L_1$ loss on the frozen base's $4096$-D planning features divided by scale $0.4719$; and $L_{\text{out}}$ is a Smooth-$L_1$ ($\beta{=}0.5$) loss over cumulative trajectories of all six navigation branches. The tail residual-energy regularizer is
\begin{equation}
\mathcal{L}_{\mathrm{res}} = \frac{1}{2}\sum_{\ell=5}^{6}\mathbb{E}_{i}\!\left[\frac{\operatorname{mean}_{d}(u_{\ell i,d}^{2})}{\max(\operatorname{mean}_{d}(\operatorname{sg}(q_{\ell i,d})^{2}),\,10^{-8})}\right],
\end{equation}
added with weight $0.01$ in Eq.~(8) of the main paper.

The shared operators are
\begin{align}
H_\beta(z) &= \operatorname{SmoothL1}_\beta([z]_+,0),\\
\mathcal{M}(x,m) &= \frac{\sum_i m_i x_i}{\max(\sum_i m_i,\,1,\,0.1 N_b)},\\
v(p) &= 1.5\|p_1\|_2 + 0.5\|p_2\|_2,\\
\Delta p_{it} &= p_{it}-y_{it}.
\end{align}
with $N_b$ the current actual batch size, $p$ and $y$ the $0.5$\,s displacement increments, and $\operatorname{mean}$ taken over anchors.

\noindent\textbf{Longitudinal Braking} ($w_{\text{long}}{=}0.30$):
\begin{align}
e_i &= H_{0.50}\!\left(v(p_i)-v(y_i)-0.10\right),\\
a_{it} &= H_{0.30}\!\left(\Big[\sum_{k\le t}\Delta p_{ik}\Big]\cdot\hat{\mathbf{t}}_{it}-0.10\right),\\
\mathcal{L}_{\text{long}} &= \mathcal{M}\!\left(e + 0.5(0.25a_1+0.75a_2),\,m_{\text{long}}\right).
\end{align}
The trigger is $m_{\text{long}}=\text{hard}\lor(\text{risk}\land(\text{decel}\lor\text{coasting}))$, where $\text{risk}=\text{closest}\lor\text{coasting}$: \emph{closest} takes the smaller of the two expert-box clearances (tangent heading and logged heading) and requires it below $0.75$\,m; \emph{coasting} requires clearance below $0.35$\,m from constant-speed arc-length extrapolation along the expert path (using the terminal heading when the path is shorter); \emph{decel} requires $v\ge0.50$\,m/s with a speed drop of at least $0.50$\,m/s (or peak brake at least $0.25$ with a speed drop of at least $0.25$\,m/s); and \emph{hard} requires $v\ge0.50$\,m/s with a speed drop of at least $0.80$\,m/s and peak brake at least $0.50$.

\noindent\textbf{Geometric Clearance} ($w_{\text{geo}}{=}0.25$): the 2D SAT signed clearance $\delta_{itj}$ uses stop-gradient yaw and differentiable centers, with capped margin $\tau=\max(0,\min(\delta^\star-0.002,\tau_{\text{cls}}))$ ($0.25$\,m for vehicles, $0.40$\,m for pedestrians):
\begin{align}
\ell_{itj} &= H_{0.10}(\tau-\delta_{itj}) + 2H_{0.10}(-\delta_{itj}-0.002),\\
\mathcal{L}_{\text{geo}} &= \mathcal{M}\!\left(\tfrac{1}{2}\sum_{t=1}^2\max_{j\in\mathcal{V}_{it}}\ell_{itj},\,m_{\text{geo}}\right),
\end{align}
with $m_{\text{geo}}=\text{risk}\land\text{current\_clear}\land\text{label\_clear}$, where \emph{current\_clear} and \emph{label\_clear} require no vehicle-box overlap at the current pose and expert future poses, respectively, under same-height filtering; supervision geometry uses recorded expert-box yaw plus predicted relative tangent turn. Here $\mathcal{V}_{it}$ is the set of same-height vehicles or pedestrians in the first second that satisfy \emph{close} or \emph{approach} (with \emph{approach} additionally requiring current speed $\ge0.50$\,m/s); an empty set contributes zero.

\noindent\textbf{Anti-Inertia} ($w_{\text{hist}}{=}0.02$): on $m_{\text{hist}}=m_{\text{long}}\land(\text{decel}\lor\text{hard})$, valid D1 and PRIME-Lite outputs are independently zeroed by deterministic SHA-256 hashing with $p_{\text{drop}}{=}0.22$, and speed excess is supervised on samples dropped in the same forward pass:
\begin{equation}
\mathcal{L}_{\text{hist}} = \mathcal{M}\!\left(e,\,(d_{\text{D1}}\lor d_{\text{PRIME}})\land m_{\text{hist}}\right).
\end{equation}

\noindent\textbf{Speed Preservation} ($w_{\text{pres}}{=}0.03$):
\begin{equation}
\mathcal{L}_{\text{pres}} = \mathcal{M}\!\left(H_{0.25}(\min(v(y),v_{\text{log}})-0.10-v(p)),\,m_{\text{pres}}\right),
\end{equation}
triggered on regular cruise or turning frames when: (i) all anchors at every $5$ frames in $[-10,+10]$ are present and carry no longitudinal/risk/decel flags; (ii) every raw frame in $[-5,+10]$ has finite values and brake $\le0.05$, while a speed drop relative to the current frame $\le0.15$\,m/s is checked only on $[0,+10]$; and (iii) current speed $\ge0.50$\,m/s, expert-proxy speed $\ge0.05$\,m/s, and current speed $\le1.1\times$ expert-proxy speed; regular turns and cruise use heading thresholds $0.13$ and $0.05$\,rad, and cruise additionally requires an absolute first-second speed change $<0.30$\,m/s.

The four weights are $(w_{\text{long}},w_{\text{geo}},w_{\text{hist}},w_{\text{pres}})=(0.30,0.25,0.02,0.03)$, active from Epoch~1 with a two-epoch half-weight warm-up ($\lambda_e{=}0.5$ for Epochs~1--2, $\lambda_e{=}1.0$ for Epochs~3--10).

\subsection*{A.4. Training, Runtime, and cuDNN GRU Details}
Experiments use CUDA~12.8 and PyTorch~2.7.0. The Route~25358 efficiency test replays $90$ history frames, performs a $30$-frame warmup, and times $100$ synchronized \texttt{agent.run\_step} calls. Optimization uses per-stage reset AdamW with weight decay $0.01$, $5\%$ linear warmup followed by cosine decay to $15\%$ of the base learning rate, and global $L_2$ gradient clipping at $1.0$ with \texttt{error\_if\_nonfinite=True}.

During training, we keep only the frozen student \texttt{nn.GRU} layers (dropout$=0$, weights frozen) in \texttt{train()} mode across each epoch, so that cuDNN reserves the input-gradient workspace while retaining cuDNN acceleration. The B+J branches additionally use per-epoch $40\%$ route-level and $20\%$ object-level dropout.

\refstepcounter{section}
\section*{Appendix B: Multi-Seed Closed-Loop and Offline Validation}
\label{app:b}

\subsection*{B.1. 54-Route Closed-Loop Multi-Seed Results}
Table~\ref{tab:s3} reports all seeds on the fixed 54-route panel. \textbf{RC} is the mean \texttt{score\_route} (average route progress), whereas \textbf{Comp.} is the percentage of fully completed ($100\%$) routes---the same convention as the main tables.

\begin{center}
  \footnotesize
  \renewcommand{\arraystretch}{0.92}
  \setlength{\tabcolsep}{3pt}
  \begin{tabular}{@{}l c c c c c c@{}}
    \toprule
    Model & DS & Strict SR & RC & Comp. & IS & Coll. (V/P/S) \\
    \midrule
    Frozen Release & 76.90 & 46.30\% (25) & 93.62\% & 83.33\% (45) & 0.808 & 28 (22/0/6) \\
    CurbDrive (seed 17) & 81.39 & 55.56\% (30) & 95.92\% & 88.89\% (48) & 0.843 & 22 (18/0/4) \\
    CurbDrive (seed 42) & 79.22 & 53.70\% (29) & 94.47\% & 87.04\% (47) & 0.825 & 24 (19/1/4) \\
    CurbDrive (seed 100) & 78.69 & 53.70\% (29) & 92.82\% & 79.63\% (43) & 0.830 & 24 (18/1/5) \\
    CurbDrive Mean $\pm$ Std & 79.77 $\pm$ 1.43 & 54.32\% $\pm$ 1.07\% & 94.40\% $\pm$ 1.55\% & 85.19\% $\pm$ 4.90\% & 0.833 $\pm$ 0.010 & 23.3 $\pm$ 1.2 (18.3/0.7/4.3) \\
    \bottomrule
  \end{tabular}
  \captionof{table}{\textbf{54-route closed-loop results across training seeds.} RC denotes mean route progress; Comp.\ denotes the fraction of fully completed routes. Standard deviations use the $n-1$ convention.}
  \label{tab:s3}
\end{center}

\subsection*{B.2. Offline Trajectory and Safety Metrics Across Seeds}
\begin{center}
  \footnotesize
  \renewcommand{\arraystretch}{0.92}
  \setlength{\tabcolsep}{3pt}
  \begin{tabular}{@{}ll c c c c c@{}}
    \toprule
    Panel & Metric & Release & Seed 17 & Seed 42 & Seed 100 & Mean $\pm$ Std \\
    \midrule
    DEV & ADE (m) & 1.158 & 1.120 & 1.117 & 1.123 & 1.120 $\pm$ 0.003 \\
    DEV & 3s FDE P95 (m) & 9.493 & 9.555 & 9.646 & 9.752 & 9.651 $\pm$ 0.099 \\
    DEV & Near-horizon overshoot mean (m) & --- & 1.169 & 1.169 & 1.164 & 1.167 $\pm$ 0.003 \\
    DEV & Near-horizon overshoot P95 (m) & --- & 2.817 & 2.853 & 2.821 & 2.830 $\pm$ 0.019 \\
    DEV & PID missed braking (/96) & --- & 27 & 27 & 29 & 27.7 $\pm$ 1.2 \\
    \midrule
    CRITICAL & ADE (m) & 0.476 & 0.401 & 0.405 & 0.403 & 0.403 $\pm$ 0.002 \\
    CRITICAL & 3s FDE P95 (m) & 2.410 & 1.875 & 1.811 & 1.778 & 1.821 $\pm$ 0.049 \\
    CRITICAL & Near-horizon overshoot mean (m) & --- & 0.087 & 0.094 & 0.091 & 0.091 $\pm$ 0.003 \\
    CRITICAL & Near-horizon overshoot P95 (m) & --- & 0.390 & 0.361 & 0.375 & 0.375 $\pm$ 0.015 \\
    CRITICAL & PID missed braking (/88) & --- & 12 & 12 & 12 & 12.0 $\pm$ 0.0 \\
    CRITICAL & Pull-out 1s overlap (logged yaw, /324) & 1 & 2 & 3 & 2 & 2.3 $\pm$ 0.6 \\
    \bottomrule
  \end{tabular}
  \captionof{table}{\textbf{Offline DEV and CRITICAL metrics across seeds.} DEV contains 1,413 anchors over 27 clips; CRITICAL contains 980 anchors over 24 clips. A dash (---) marks metrics not exported for the frozen release by the offline script. Near-horizon overshoot uses the longitudinal $\land$ risk subset (DEV $n{=}39$, CRITICAL $n{=}38$), with means averaged equally over routes and P95 computed over anchors; pull-out overlap uses the logged expert-box yaw plus predicted relative tangent turn.}
  \label{tab:s4}
\end{center}
The three seeds show nearly identical offline errors and identical CRITICAL missed-braking counts ($12/88$), indicating highly stable optimization; the variance of the 54-route closed-loop results reflects sensitivity under CARLA's multiplicative infraction penalties alongside training randomness.

\refstepcounter{section}
\section*{Appendix C: Complete Mechanism Diagnostics and Zero-Retrain Sweep}
\label{app:c}

\subsection*{C.1. Layer-Wise Query $L_2$ Drift}
\begin{center}
  \footnotesize
  \renewcommand{\arraystretch}{0.92}
  \setlength{\tabcolsep}{3pt}
  \begin{tabular}{@{}l c c c c c c@{}}
    \toprule
    Layer & DEV CurbDrive & DEV Early B+J & DEV $\Delta$ & CRIT CurbDrive & CRIT Early B+J & CRIT $\Delta$ \\
    \midrule
    L1 & 0.249 & 0.235 & --- & 0.242 & 0.230 & --- \\
    L2 & 0.154 & 0.183 & +19.2\% & 0.144 & 0.175 & +21.3\% \\
    L3 & 0.109 & 0.139 & +27.7\% & 0.100 & 0.133 & +33.0\% \\
    L4 & 0.084 & 0.108 & +28.6\% & 0.076 & 0.101 & +33.7\% \\
    L5 & 0.095 & 0.104 & --- & 0.095 & 0.101 & --- \\
    L6 & 0.095 & 0.102 & --- & 0.100 & 0.102 & --- \\
    \bottomrule
  \end{tabular}
  \captionof{table}{\textbf{Layer-wise query $L_2$ drift} relative to the frozen base on DEV and CRITICAL. Percent changes are reported for Layers~2--4, where early injection causes the largest deviation.}
  \label{tab:s5}
\end{center}

\subsection*{C.2. Residual Norm Ratio Quantiles}
\begin{center}
  \footnotesize
  \renewcommand{\arraystretch}{0.92}
  \setlength{\tabcolsep}{2.5pt}
  \begin{tabular}{@{}l l c c c c c@{}}
    \toprule
    Panel & Arm (layer) & Mean & P50 & P95 & Max & Cap hit rate \\
    \midrule
    DEV & Early B+J (L2 pre) & 56.50\% & 47.37\% & 109.37\% & 256.42\% & 99.65\% (1408/1413) \\
    DEV & Early B+J (L2 post) & 15.00\% & 15.00\% & 15.00\% & 15.00\% & 99.65\% (1408/1413) \\
    DEV & w/o Cap Only (L5) & 3.30\% & 2.31\% & 7.70\% & 62.09\% & 0.00\% (0/1413) \\
    DEV & CurbDrive (L5 pre) & 3.08\% & 2.51\% & 7.65\% & 19.33\% & 0.50\% (7/1413) \\
    DEV & CurbDrive (L5 post) & 3.07\% & 2.51\% & 7.65\% & 15.00\% & 0.50\% (7/1413) \\
    DEV & CurbDrive (L6 pre) & 0.75\% & 0.52\% & 1.76\% & 15.09\% & 0.07\% (1/1413) \\
    DEV & CurbDrive (L6 post) & 0.75\% & 0.52\% & 1.76\% & 15.00\% & 0.07\% (1/1413) \\
    \midrule
    CRITICAL & Early B+J (L2 pre) & 72.48\% & 64.47\% & 148.48\% & 327.48\% & 100.00\% (980/980) \\
    CRITICAL & Early B+J (L2 post) & 15.00\% & 15.00\% & 15.00\% & 15.00\% & 100.00\% (980/980) \\
    CRITICAL & w/o Cap Only (L5) & 4.07\% & 2.63\% & 9.86\% & 103.77\% & 0.00\% (0/980) \\
    CRITICAL & CurbDrive (L5 pre) & 3.73\% & 2.82\% & 8.91\% & 18.61\% & 0.71\% (7/980) \\
    CRITICAL & CurbDrive (L5 post) & 3.73\% & 2.82\% & 8.91\% & 15.00\% & 0.71\% (7/980) \\
    CRITICAL & CurbDrive (L6 pre) & 0.73\% & 0.36\% & 2.17\% & 22.01\% & 0.10\% (1/980) \\
    CRITICAL & CurbDrive (L6 post) & 0.73\% & 0.36\% & 2.17\% & 15.00\% & 0.10\% (1/980) \\
    \bottomrule
  \end{tabular}
  \captionof{table}{\textbf{Residual-norm-ratio quantiles on DEV and CRITICAL.} Means, P50, P95, and maxima are computed on valid-target anchors (DEV $n{=}1{,}408$, CRITICAL $n{=}980$); hit rates use all panel anchors (1,413 / 980). Although \texttt{w/o Cap Only} disables the cap, 28 DEV and 29 CRITICAL anchors still exceed the $15\%$ line. Across the three seeds, L5 pre-cap maxima on DEV/CRITICAL and cap-hit rates are Seed~42: $22.02\%/23.67\%$ ($0.71\%/1.43\%$) and Seed~100: $16.05\%/18.94\%$ ($0.21\%/0.92\%$); Seed~17 rows appear above.}
  \label{tab:s6}
\end{center}

\subsection*{C.3. Raw Gate Response Across Valid-Target Buckets}
\begin{center}
  \footnotesize
  \renewcommand{\arraystretch}{0.92}
  \setlength{\tabcolsep}{3pt}
  \begin{tabular}{@{}l ccc ccc ccc@{}}
    \toprule
    & \multicolumn{3}{c}{DEV} & \multicolumn{3}{c}{CRITICAL} & \multicolumn{3}{c}{Combined} \\
    \cmidrule(lr){2-4}\cmidrule(lr){5-7}\cmidrule(lr){8-10}
    $N_{\text{valid}}$ & $g_J$ & $g_{B_5}$ & $g_{B_6}$ & $g_J$ & $g_{B_5}$ & $g_{B_6}$ & $g_J$ & $g_{B_5}$ & $g_{B_6}$ \\
    \midrule
    0 & \textbf{0.272} & \textbf{0.054} & \textbf{0.095} & --- & --- & --- & \textbf{0.272} & \textbf{0.054} & \textbf{0.095} \\
    1--4 & 0.121 & 0.047 & 0.029 & 0.098 & 0.029 & 0.016 & 0.111 & 0.039 & 0.023 \\
    5--12 & 0.104 & 0.047 & 0.033 & 0.102 & 0.049 & 0.029 & 0.103 & 0.048 & 0.031 \\
    $>$12 & 0.070 & 0.046 & 0.029 & 0.119 & 0.048 & 0.024 & 0.085 & 0.046 & 0.027 \\
    \midrule
    Overall & 0.097 & 0.047 & 0.031 & 0.104 & 0.046 & 0.026 & \textbf{0.100} & \textbf{0.046} & \textbf{0.029} \\
    \bottomrule
  \end{tabular}
  \captionof{table}{\textbf{Raw gate response across valid-target buckets.} Means are shown for DEV, CRITICAL, and their combination. Empty-scene anchors ($N_{\text{valid}}{=}0$, DEV/combined $n{=}5$, CRITICAL $n{=}0$) produce a pronounced $g_J$ spike; the combined overall row uses $n{=}2{,}393$. Bucket sizes are DEV $5/209/791/408$, CRITICAL $0/158/652/170$, and combined $5/367/1443/578$ for $N_{\text{valid}}=0$, $1$--$4$, $5$--$12$, and $>12$.}
  \label{tab:s7}
\end{center}

\begin{samepage}
\subsection*{C.4. Zero-Retrain $\rho$ Sweep}
\begin{center}
  \footnotesize
  \renewcommand{\arraystretch}{0.92}
  \setlength{\tabcolsep}{3pt}
  \begin{tabular}{@{}l c c c c c c@{}}
    \toprule
    & \multicolumn{3}{c}{DEV} & \multicolumn{3}{c}{CRITICAL} \\
    \cmidrule(lr){2-4}\cmidrule(lr){5-7}
    $\rho$ & ADE (m) & $\Delta$ADE (mm) & L5 hit rate & ADE (m) & $\Delta$ADE (mm) & L5 hit rate \\
    \midrule
    0.05 & 1.1249 & +4.57 & 12.17\% & 0.4033 & +2.68 & 23.88\% \\
    0.10 & 1.1231 & +2.71 & 2.48\% & 0.4007 & +0.14 & 3.78\% \\
    0.15 (trained) & 1.1204 & 0.00 & 0.50\% & 0.4006 & 0.00 & 0.71\% \\
    0.25 & 1.1200 & $-$0.32 & 0.00\% & 0.3999 & $-$0.69 & 0.00\% \\
    0.40 & 1.1200 & $-$0.32 & 0.00\% & 0.3999 & $-$0.69 & 0.00\% \\
    $\infty$ & 1.1200 & $-$0.32 & 0.00\% & 0.3999 & $-$0.69 & 0.00\% \\
    \bottomrule
  \end{tabular}
  \captionof{table}{\textbf{Zero-retrain $\rho$ sweep.} $\Delta$ADE is measured in millimeters relative to the trained $\rho{=}0.15$ model; hit rate is the fraction of anchors where Layer-5 updates are capped.}
  \label{tab:s8}
\end{center}
\end{samepage}

\fi

\end{document}